\documentclass[10pt,twocolumn,letterpaper]{article}

\usepackage{dicta}
\usepackage{times}
\usepackage{epsfig}
\usepackage{graphicx}
\usepackage{amsmath}
\usepackage{amssymb}
\usepackage{xcolor}

\usepackage[pagebackref=true,breaklinks=true,letterpaper=true,colorlinks,bookmarks=false]{hyperref}

\dictafinalcopy 

\def\dictaPaperID{130} 

\ifdictafinal\fi
\begin{document}

\title{TRACE: Towards Scalable Tray-Level Insect Digitisation}

\author{Ahalya Ravendran, Feng Xu, Madhawa Perera, Lars Petersson, Dadong Wang, Brendan Tidd and Xun Li \\
CSIRO Technology\\
Australia\\
{\tt\small ahalya.ravendran@csiro.au}
\and
}

\maketitle

\begin{abstract}
Digitising insect collections at scale remains a challenging and labour-intensive process, as existing 3D reconstruction pipelines typically require specimens to be isolated before image acquisition. We present an automated pipeline for reconstructing multiple insect specimens captured simultaneously within a single tray. Our approach leverages prompt-driven video segmentation to detect insects and propagate object masklets across an image sequence while maintaining persistent object identities. These tracked identities are used to automatically partition the captured images into per-specimen datasets, enabling independent 3D reconstruction without manual intervention. The pipeline also segments specimen labels, providing a groundwork for integrating visual reconstruction with specimen metadata. We evaluate the proposed pipeline on a newly collected dataset comprising sixteen trays containing between one and twenty insect specimens of varying sizes and densities. Experimental results demonstrate reliable identity propagation across viewpoints and successful generation of individual reconstruction datasets from complex multi-specimen scenes. The proposed pipeline significantly reduces manual processing and represents a step toward scalable, automated digitisation of natural history collections.
\end{abstract}

\section{Introduction}
Natural history museums contain millions of pinned insect specimens that provide an irreplaceable record of global biodiversity and are increasingly being digitised to support taxonomy, ecological research, and long-term preservation~\cite{mantle2012whole, postema2025drawerdissect}. While recent advances in imaging systems, robotics, and computer vision have accelerated museum digitisation~\cite{pustilnik2026copis, plum2021scant}, producing three-dimensional models of individual insects remains a labour-intensive process that typically requires specimens to be manually isolated before image acquisition.

\begin{figure}[t]
\begin{center}
\includegraphics[width=\linewidth]{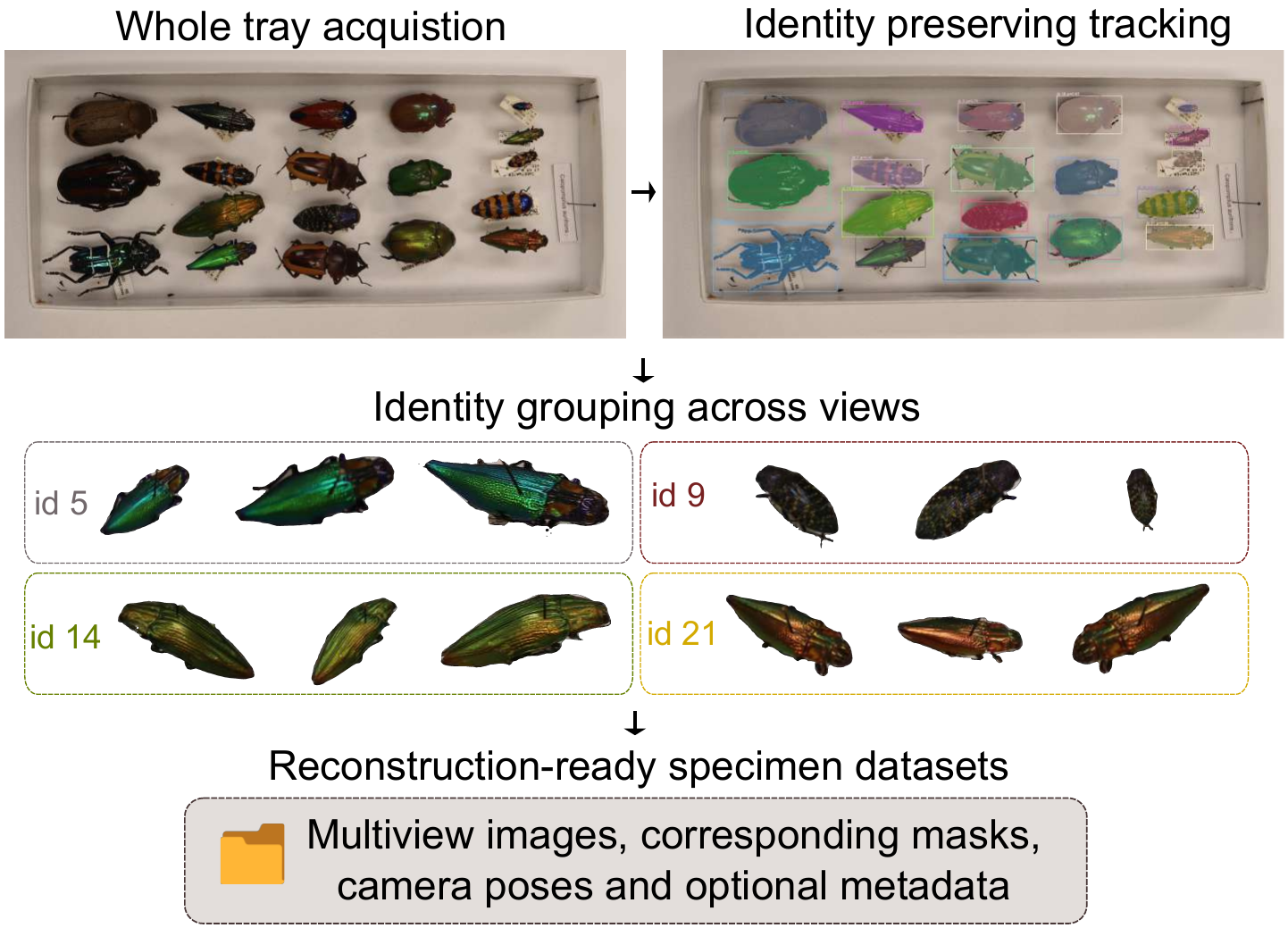}
\end{center}
   \caption{Automated digitisation of multiple pinned insect specimens directly from tray-level image acquisition. Our method associates observations belonging to each specimen across multiple viewpoints, enabling independent three-dimensional reconstruction without manual specimen isolation.}
\label{fig:abstract}
\end{figure}

Whole-tray imaging offers an attractive alternative by capturing multiple specimens simultaneously. However, reconstructing individual insects directly from tray-level image sequences remains challenging because observations belonging to different specimens become intermixed across viewpoints. Existing reconstruction methods generally assume that the input images correspond to a single object with known image associations~\cite{schonberger2016structure, kerbl20233d}, making them unsuitable for direct application to multi-specimen tray captures.

To address this challenge, we present \textbf{TRACE}, an automated whole-tray digitisation pipeline that converts multi-view image sequences into reconstruction-ready datasets for individual insect specimens. The proposed framework combines prompt-driven segmentation, identity refinement, automatic specimen dataset generation, adaptive camera pose estimation, and mask-aware Gaussian reconstruction into a unified end-to-end workflow. By eliminating manual specimen isolation, TRACE enables scalable specimen-level digitisation using only a single moving camera operating under typical indoor laboratory conditions. Figure~\ref{fig:abstract} illustrates the proposed workflow. Instead of reconstructing insects directly from a mixed tray sequence, TRACE first partitions the captured observations into identity-consistent specimen datasets, which are subsequently used for independent camera pose estimation and three-dimensional reconstruction.

The main contributions of this work are:
\begin{itemize}
\item We present an automated whole-tray digitisation pipeline that detects, tracks, and partitions multiple pinned insects into independent reconstruction-ready image collections, eliminating the need for manual specimen isolation prior to reconstruction.
\item We introduce an identity refinement strategy that improves the consistency of specimen associations across multiple viewpoints, enabling reliable grouping of observations into reconstruction-ready image collections.
\item We demonstrate that high-throughput specimen-level reconstruction can be achieved directly from tray-level acquisitions using only a single moving camera under typical indoor lighting, providing a practical alternative to specialised multi-camera digitisation systems.

\end{itemize}
\section{Related Work}
\subsection{Automated Museum and Biodiversity Digitisation}
Large-scale digitisation of natural history collections has become increasingly important for biodiversity preservation, taxonomy, and ecological research. Existing digitisation systems generally follow one of two paradigms. High-throughput imaging platforms employ specialised hardware, including multiple calibrated cameras, robotic acquisition systems, and controlled illumination, to rapidly document entire collection drawers or insect trays~\cite{mantle2012whole, pustilnik2026copis,postema2025drawerdissect}. These systems primarily focus on efficient visual documentation and catalogue generation. Conversely, specimen-level digitisation workflows isolate individual insects before acquisition to recover detailed three-dimensional morphology through photogrammetry or multi-view reconstruction~\cite{nguyen2014capturing, plum2021scant}. While these approaches provide high-quality reconstructions, they require manual specimen separation, limiting scalability for large museum collections. In contrast, our work bridges these paradigms by enabling specimen-level reconstruction directly from tray-level acquisitions using only a single moving camera under unconstrained indoor lighting.

\subsection{Multi-Object Tracking and Video Object Segmentation}
Multi-object tracking (MOT) aims to maintain consistent object identities across image sequences and is a fundamental problem in computer vision with applications in surveillance, autonomous driving, and robotic perception~\cite{luiten2021hota, dendorfer2021motchallenge}. Traditional tracking-by-detection methods, including SORT~\cite{bewley2016simple}, DeepSORT~\cite{wojke2017simple}, ByteTrack~\cite{zhang2022bytetrack}, and BoT-SORT~\cite{aharon2022bot}, associate detections using motion and appearance models. More recently, video object segmentation methods such as AOT~\cite{yang2021associating}, XMem~\cite{cheng2022xmem}, and foundation models including SAM2~\cite{ravi2025sam} and SAM3~\cite{carion2025sam3segmentconcepts} have significantly improved long-term mask propagation through memory-based representations. Unlike conventional MOT, where tracking is the final objective, our work uses persistent identities to partition tray-level observations into specimen-specific image collections for downstream reconstruction.

\subsection{Multi-View Reconstruction}
Multi-view reconstruction techniques, including Structure-from-Motion pipelines such as COLMAP~\cite{schonberger2016structure}, neural radiance fields~\cite{mildenhall2021nerf, gao2022nerf}, and Gaussian splatting~\cite{kerbl20233d}, have substantially advanced the reconstruction of three-dimensional geometry from image collections. These methods generally assume that the input observations correspond to a single object or scene with known image associations. Consequently, they do not address the preceding challenge of separating multiple objects observed simultaneously within a shared capture sequence. Our work complements these reconstruction methods by automatically generating identity-consistent image collections for each insect, allowing existing reconstruction pipelines to operate directly on tray-level acquisitions without manual specimen isolation.

\section{Methodology}
\subsection{Overview}
\begin{figure*}[t]
\begin{center}
\includegraphics[width=0.8\linewidth]{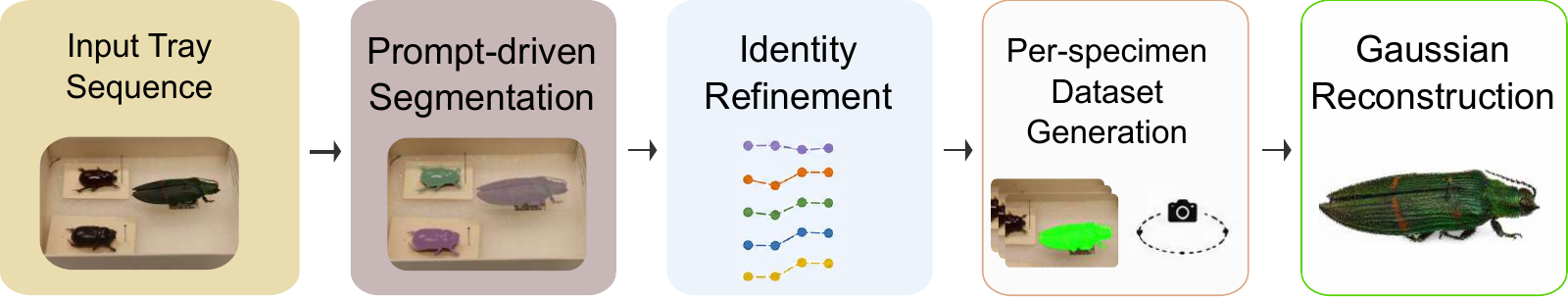}
\end{center}
   \caption{Overview of the proposed TRACE pipeline for automated tray-level insect digitisation. Starting from a multi-view image sequence, the pipeline performs segmentation, identity refinement, per-specimen dataset generation, camera pose estimation, and mask-aware reconstruction to produce individual digital insect models.}
\label{fig:pipeline}
\end{figure*}

The proposed pipeline automatically converts a tray-level image sequence into independent reconstruction-ready datasets for each insect as shown in Figure~\ref{fig:pipeline}. Given a sequence of images captured around an insect tray, the pipeline first performs prompt-driven video segmentation to detect and track all visible insects. The resulting object tracks are refined using an appearance-consensus strategy to remove inconsistent observations before generating object-centric image datasets. Camera poses are then estimated using an adaptive pose estimation strategy, followed by mask-aware Gaussian reconstruction to obtain individual three-dimensional insect models.

\subsection{Prompt-driven Multi object Segmentation}
\begin{figure}[t]
\begin{center}
\includegraphics[width=\linewidth]{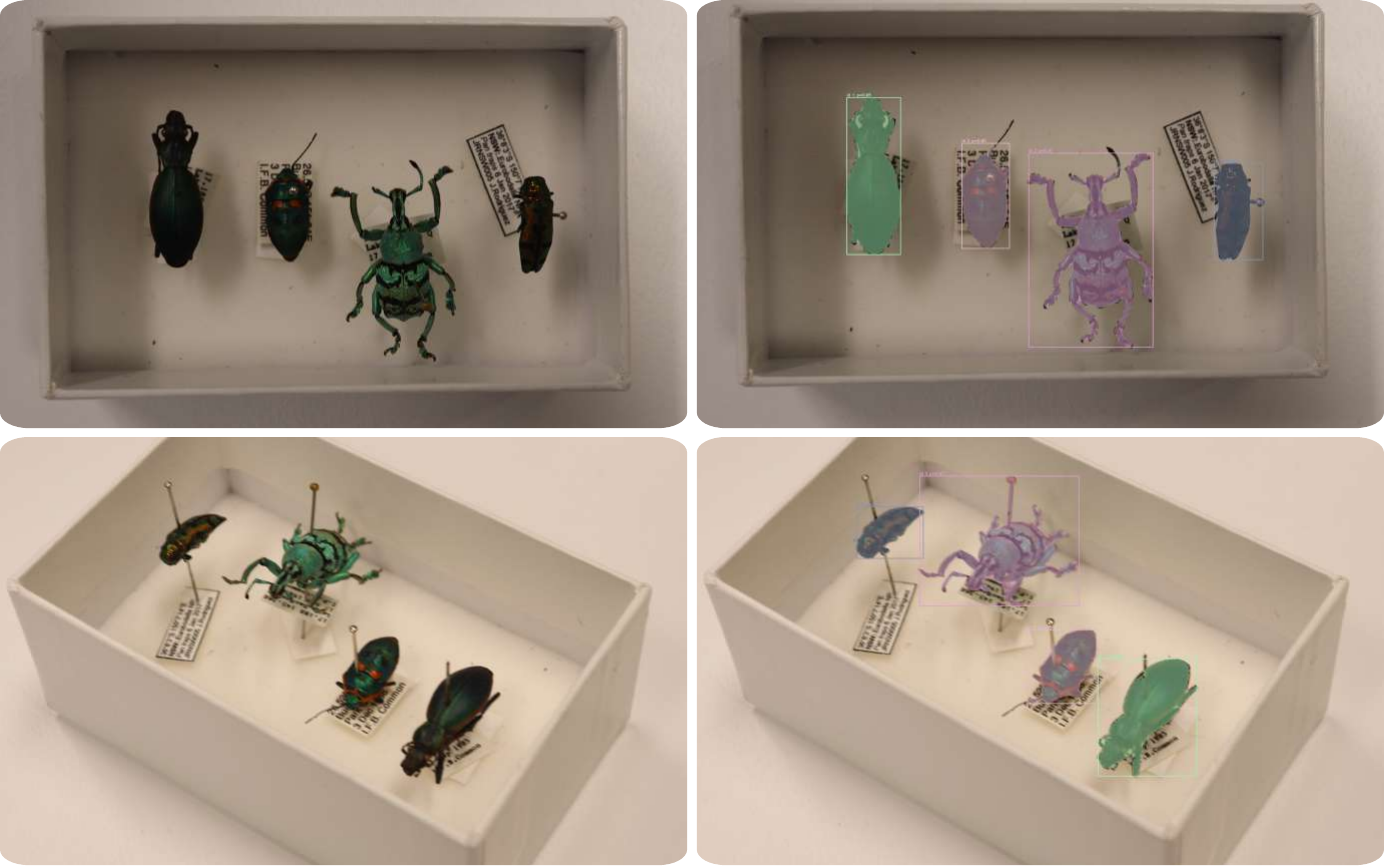}
\end{center}
   \caption{Prompt-driven multi-object segmentation using SAM3. Individual insect specimens are consistently segmented across multiple viewpoints despite substantial changes in viewpoint, perspective, and illumination, providing reliable inputs for downstream identity association.}
\label{fig:trayinsect}
\end{figure}

Given a tray image sequence, insects are first detected and segmented using the SAM3 video predictor. A single text prompt $insect$ is provided on the initial frame, after which SAM3 propagates segmentation masks throughout the image sequence while maintaining persistent object identifiers as shown in Figure~\ref{fig:trayinsect}. Each propagated masklet corresponds to an insect hypothesis, producing a set of raw object tracks across the captured viewpoints. For every observation, the corresponding segmentation mask, confidence score, and object identifier are stored for subsequent processing.

\subsection{Identity Refinement}
Although SAM3 maintains object identities throughout the image sequence, incorrect associations may still occur when neighbouring insects exhibit similar appearance or undergo significant viewpoint changes. Since reconstruction is particularly sensitive to incorrect image associations, we refine each track before generating the reconstruction dataset.

For each tracked specimen, the segmented insect region is extracted using the predicted mask and represented using masked colour, texture, and geometric descriptors. The similarity between two observations is computed using cosine similarity,

\begin{equation}
s_{ij}=
\frac{\mathbf{f}_i^{\top}\mathbf{f}_j}
{\|\mathbf{f}_i\|\|\mathbf{f}_j\|},
\end{equation}

where $\mathbf{f}_i$ and $\mathbf{f}_j$ denote the feature descriptors extracted from observations $i$ and $j$, respectively.

Observations with similar appearance are connected to form a similarity graph. The dominant connected component is selected as the refined track, while inconsistent observations are discarded before reconstruction. This refinement favours reliable specimen association over retaining all observations, reducing identity contamination within the reconstruction dataset and improving the quality of downstream camera pose estimation and three-dimensional reconstruction.

\subsection{Object-Centric Dataset Generation}
Each refined track is converted into an independent reconstruction dataset. RGB images are combined with their corresponding segmentation masks to produce RGBA images, removing background pixels while preserving only the visible insect. To improve downstream reconstruction, crops are generated such that the insect occupies approximately 40\% of the output image. This adaptive cropping strategy ensures sufficient image resolution for small specimens while maintaining consistent image dimensions across all tracks.

\begin{figure*}[t]
\begin{center}
\includegraphics[width=\linewidth]{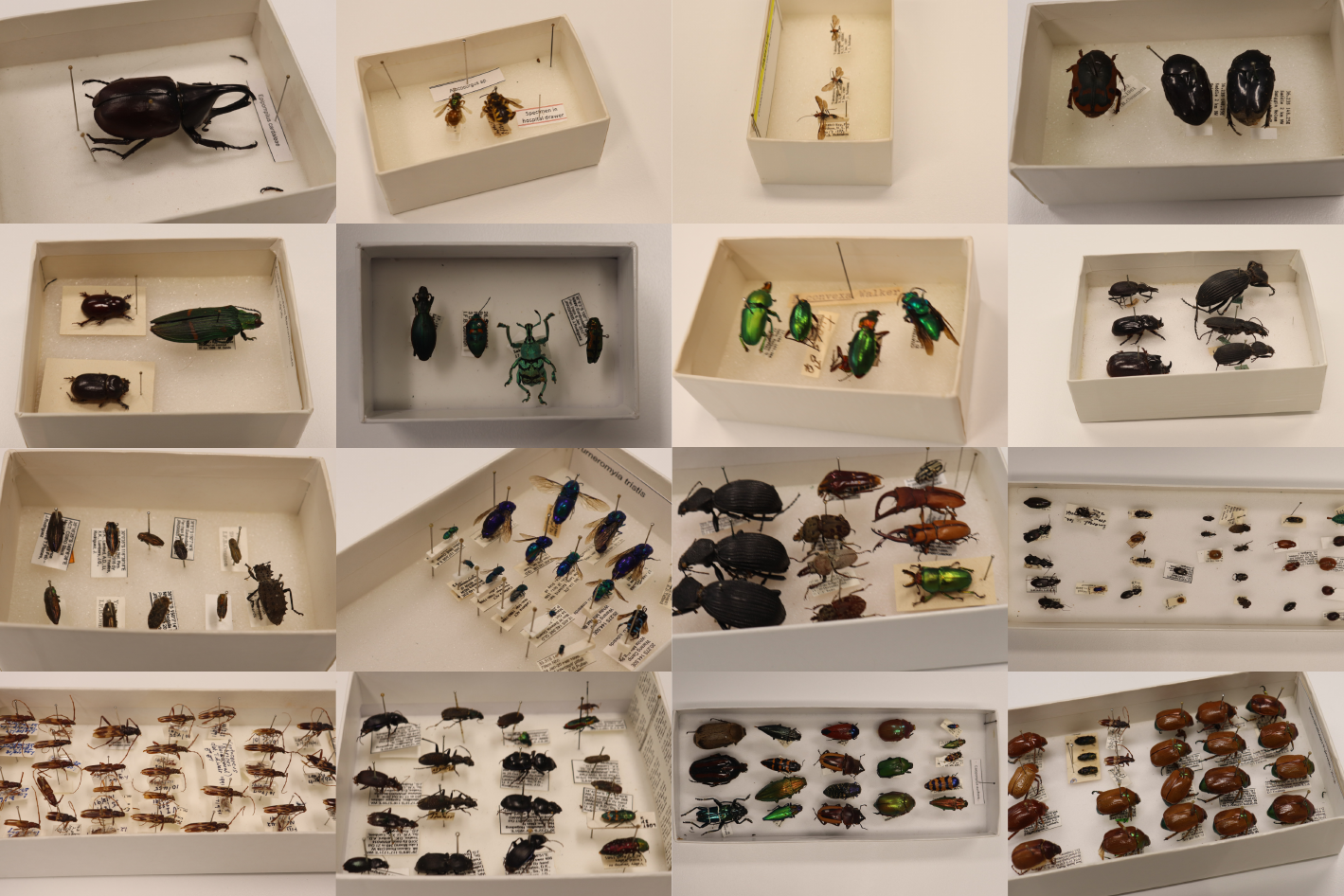}
\end{center}
   \caption{Representative trays from the proposed dataset showing increasing specimen density (1–20 insects per tray). The dataset includes diverse insect species captured under unconstrained indoor laboratory lighting using a single moving camera, reflecting realistic museum digitisation conditions.}
\label{fig:dataset}
\end{figure*}

\subsection{Adaptive Camera Pose Estimation}
Camera poses are estimated independently for each specimen dataset. The pipeline first attempts pose estimation using COLMAP~\cite{schonberger2016structure} on the masked object images. When insufficient feature correspondences prevent reliable registration, the pipeline automatically falls back to a learning-based pose estimator~\cite{wang2025vggt}. This adaptive strategy improves robustness across sparse image collections while preserving compatibility with existing reconstruction pipelines.

\subsection{Mask-aware Reconstruction}
The reconstructed image collections are used to generate individual three-dimensional insect models using a mask-aware Cinematic Gaussian Splatting framework~\cite{niedermayr2024novel}. The optimisation incorporates silhouette supervision together with foreground and background masking losses, reducing the influence of surrounding tray content while preserving fine specimen structures. Each reconstructed model is subsequently exported for interactive visualisation and downstream digitisation.

\subsection{Evaluation}
We compute three intrinsic dataset quality metrics to assess the quality of the generated specimen datasets without requiring manual annotations. Appearance cohesion measures the average similarity between each observation and the representative appearance of its track, where higher values indicate greater visual consistency. Crop stability measures the consistency of the normalised specimen masks across viewpoints, reflecting the stability of the generated crops. View coverage measures the temporal span of the retained observations relative to the original capture sequence, indicating whether sufficient viewpoint diversity is preserved after refinement.

\section{Experiments}
\subsection{Dataset}
We evaluate the proposed pipeline on a newly collected dataset comprising 16 insect trays containing between 1 and 20 pinned insect specimens per tray, as shown in Figure~\ref{fig:dataset}. The dataset includes diverse insect species with varying sizes, morphologies, and specimen densities, resulting in different levels of occlusion and visual complexity representative of practical museum digitisation scenarios. Image sequences were acquired using a Canon camera (shutter speed: 1/40 s, aperture: f/8, focal length: 56 mm equivalent, ISO 400) while moving around each tray to capture multiple viewpoints. To reflect realistic deployment conditions, all data were collected under typical indoor laboratory lighting without controlled illumination. Each tray was subsequently processed using the proposed end-to-end pipeline to produce identity-consistent, reconstruction-ready datasets for individual insect specimens.

\begin{table*}[t]
\centering
\caption{Evaluation of TRACE as a specimen dataset generation pipeline. Image retention is the proportion of observations retained after refinement, appearance consistency measures the visual consistency of observations within each track, and crop stability quantifies the consistency of normalised specimen crops. Reconstruction success is computed only over the datasets retained by the corresponding pipeline variant and therefore should not be interpreted as end-to-end yield from the initial tracks.}
\centering
\label{tab:dataset_generation}
\begin{tabular}{lcccc}
\hline
Pipeline &
\begin{tabular}{c}Image\\Retention (\%)\end{tabular} &
\begin{tabular}{c}Appearance\\Consistency $\uparrow$\end{tabular} &
\begin{tabular}{c}Crop\\Stability $\uparrow$\end{tabular} &
\begin{tabular}{c}Reconstruction\\Success (\%) $\uparrow$\end{tabular}\\
\hline
Baseline (SAM3-MoT) & 100.0 & 0.903 & 0.385 & 84.2\\
Trace w/ Identity Consensus & 83.4 & 0.955 & 0.570 & 91.6\\
TRACE (Full Pipeline) & 73.4 & \textbf{0.957} & \textbf{0.972} & \textbf{97.9}\\
\hline
\end{tabular}
\end{table*}

\subsection{TRACE Dataset Generation}
The primary objective of TRACE is to transform tray-level image sequences into reconstruction-ready datasets for individual insect specimens. Starting from the raw multi-object tracks produced by SAM3-MOT, TRACE progressively refines specimen identities, removes inconsistent observations, normalises specimen crops, and verifies that sufficient multi-view observations remain for downstream reconstruction.

Table~\ref{tab:dataset_generation} summarises the effects of the successive pipeline stages on dataset generation quality. Across all trays, TRACE produces 243 reconstruction-ready specimen datasets from 357 initial track hypotheses, i.e., 68.1\% pass the minimum eight-view and quality criteria and are submitted to reconstruction, with an average of 16.6 informative observations per retained dataset. Compared with the raw SAM3-MOT tracks, TRACE substantially improves the internal consistency of the generated datasets. Appearance cohesion increases from 0.903 to 0.957, while crop stability improves from 0.385 to 0.972 through identity consensus and crop normalisation. Although the refinement stages intentionally remove inconsistent observations, 86.2\% of the final specimen datasets still satisfy the minimum eight-view requirement for downstream reconstruction. The reduction in dataset count does not necessarily correspond to lost specimens, as the initial track hypotheses may include fragments that are consolidated through identity refinement, while ambiguous or low-quality observations are discarded. Consequently, the reported rates are track-level pipeline yields rather than specimen-level recall measured against manually annotated identities.

\subsection{Reconstruction Performance}
To validate the effectiveness of the automatically generated specimen datasets, each reconstruction-ready dataset was independently reconstructed using the downstream reconstruction pipeline. Rather than evaluating a new reconstruction algorithm, this experiment verifies that the datasets produced by TRACE contain sufficient viewpoint diversity and geometric consistency for successful three-dimensional reconstruction.

Table~\ref{tab:reconstruction} summarises the reconstruction results across increasing tray complexity. Despite the increasing number of specimens and greater visual clutter in the hard trays, TRACE consistently generates datasets suitable for reconstruction. Across all successful reconstructions, an average of 18.6 images were registered, producing approximately 210\,k retained sparse points per specimen. The reconstructed models achieved consistent image quality across all difficulty levels, with validation PSNR ranging from 15.9-19.4~dB and SSIM values between 0.434 and 0.557. Among the 243 datasets that passed the eligibility criteria, 238 were successfully reconstructed, giving a Reconstruction success rate of 97.9\%. When the 357 initial track hypotheses are used as the denominator, these reconstructions correspond to an end-to-end track-level yield of 66.7\%, which includes losses during dataset refinement and eligibility filtering. This track-level yield should not be interpreted as specimen-level recall because the initial tracks were not matched one-to-one to manually annotated physical specimens.

Camera pose estimation was performed predominantly using COLMAP, with VGGT required for only four specimens.
\begin{table}[b]
\centering
\caption{Reconstruction performance of the specimen datasets generated by TRACE. Results are averaged over successful reconstructions.}
\label{tab:reconstruction}
\begin{tabular}{lcccc}
\hline
Difficulty & Sparse Pts & PSNR & SSIM & Time (s) \\
\hline
Easy   & 195,761 & 19.43 & 0.557 & 370 \\
Medium & 204,210 & 15.96 & 0.456 & 397 \\
Hard   & 213,137 & 15.87 & 0.434 & 408 \\
\hline
\end{tabular}
\end{table}

\subsection{Qualitative Results}
\begin{figure*}[t]
\begin{center}
\includegraphics[width=\linewidth]{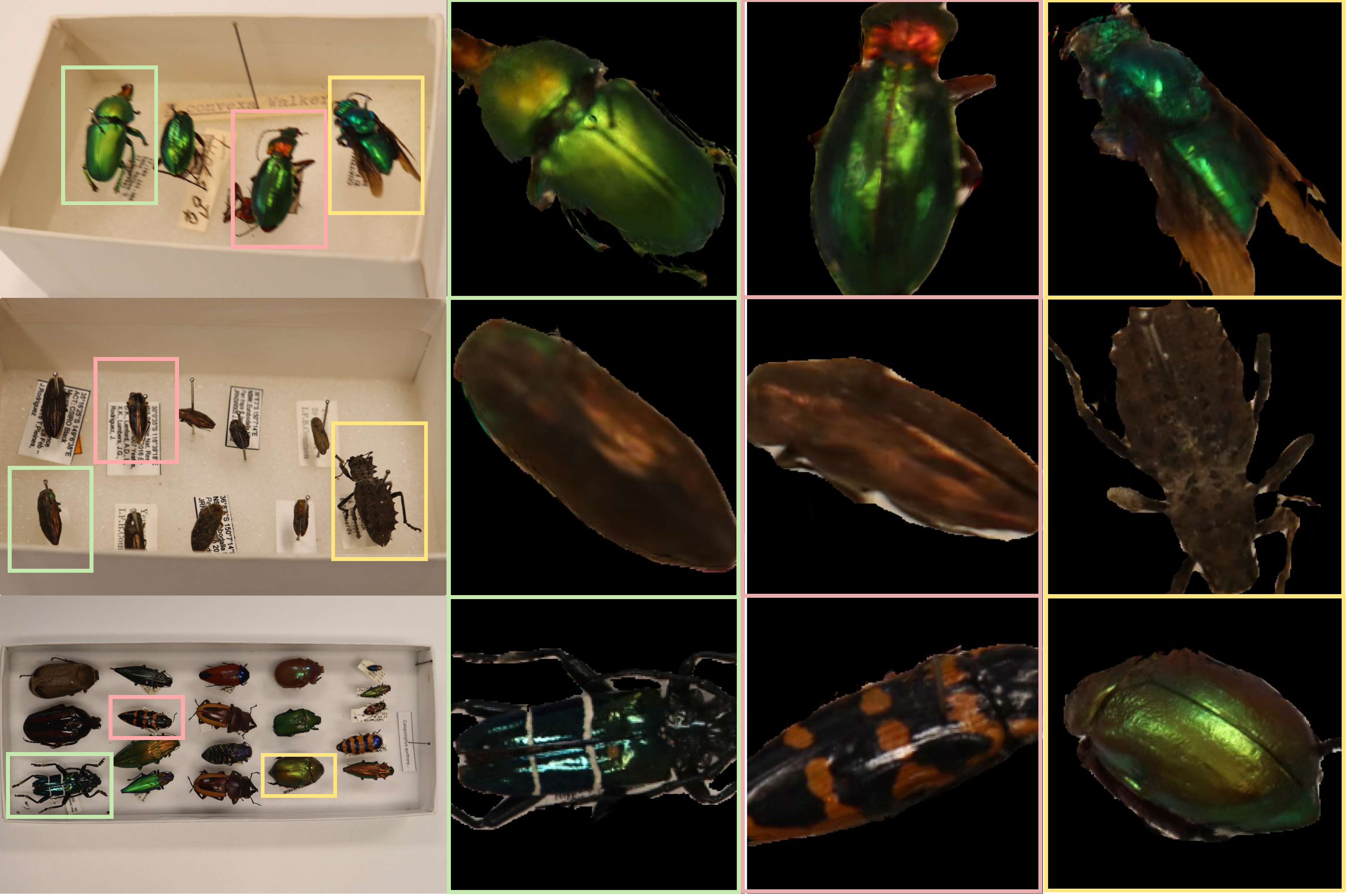}
\end{center}
   \caption{Representative reconstruction results produced by TRACE. From left to right, each row shows the input tray with selected specimens, followed by multiple views of the reconstructed 3D models. The examples demonstrate successful specimen-level reconstruction from trays containing increasing numbers of insects and varying scene complexity.}
\label{fig:qualitative}
\end{figure*}

Figure~\ref{fig:qualitative} presents representative examples of the proposed pipeline. Each column shows an insect extracted from an easy, medium, and hard tray together with the corresponding reconstructed model. Despite substantial variation in specimen density and viewpoint, TRACE consistently generates identity-consistent specimen datasets that enable successful downstream reconstruction. Qualitative reconstruction results across increasing tray complexity. From left to right, each row shows the original tray image with the selected specimen highlighted, followed by the corresponding reconstructed insect model. The examples illustrate successful specimen-level reconstruction from trays containing increasing numbers of insects, demonstrating that TRACE generates reconstruction-ready datasets across varying scene complexity.

\subsection{Qualitative Label Demonstration}
Although the primary objective of TRACE is to generate reconstruction-ready specimen datasets, the identity-consistent associations produced by the proposed pipeline also enable preliminary specimen metadata recovery. Since museum labels are typically positioned beneath the pinned insect, candidate label regions can be associated with each tracked specimen and aggregated across multiple viewpoints.

\begin{figure}[t]
\begin{center}
\includegraphics[width=\linewidth]{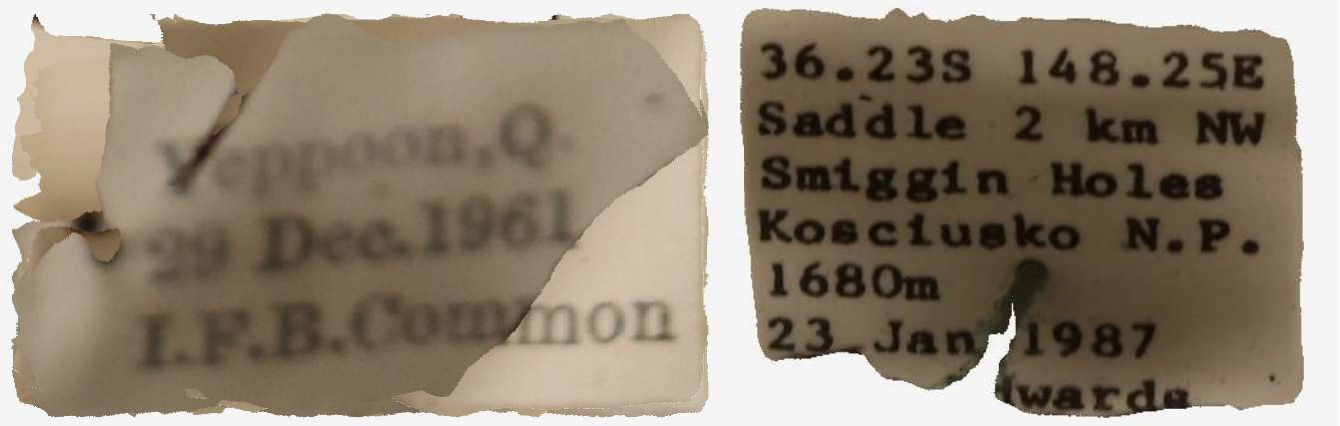}
\end{center}
   \caption{Preliminary qualitative results for automatic specimen label association. Candidate label observations associated with each tracked insect are aligned and fused across multiple viewpoints to recover a more complete specimen label. While the current implementation remains affected by occlusions and limited viewpoint coverage, the fused labels demonstrate the feasibility of integrating metadata recovery with automated tray-level digitisation.}
\label{fig:label}
\end{figure}

Figure~\ref{fig:label} presents representative examples of the resulting fused label images. Rather than relying on a single observation, complementary label views are combined to recover additional textual information that may be partially occluded in individual images. The current implementation remains a proof of concept and is affected by capture quality, viewpoint distribution, and occlusions caused by the specimen itself. Nevertheless, these preliminary results demonstrate the potential for extending the proposed digitisation pipeline beyond three-dimensional reconstruction towards automatic specimen metadata association.

\subsection{Discussion}
The proposed framework demonstrates that specimen-level digitisation can be achieved directly from tray-level image sequences without requiring manual specimen isolation or specialised multi-camera acquisition systems. By combining prompt-driven segmentation, identity refinement, and automatic dataset generation, the pipeline bridges the gap between high-throughput tray imaging and specimen-level three-dimensional reconstruction. This enables existing reconstruction methods to operate directly on mixed tray acquisitions, reducing manual effort while improving the scalability of museum digitisation workflows.

The quality of the final reconstruction remains dependent on the quality of the generated image collections. Incorrect specimen associations, severe occlusions, or insufficient viewpoints may still affect camera pose estimation and reconstruction quality, particularly in densely populated trays. While the proposed identity refinement stage removes inconsistent observations, it intentionally favours precision over recall, occasionally discarding valid views to minimise identity contamination.

Although the current work focuses on reconstruction, the generated specimen-level image collections also provide opportunities for downstream museum applications. In particular, automatic segmentation of specimen labels demonstrates the potential for integrating visual reconstruction with collection metadata, paving the way towards fully automated digitisation pipelines.

Future work will investigate learned appearance representations for more robust specimen association, sparse-view reconstruction methods that further improve geometric quality from limited observations, and tighter integration of visual reconstruction with automated metadata extraction and taxonomic analysis.


\section{Conclusion}
We presented TRACE, an automated pipeline for whole-tray insect digitisation that generates reconstruction-ready image datasets for individual specimens directly from multi-view tray acquisitions. By combining prompt-driven segmentation, identity-preserving track refinement, specimen-centric dataset generation, adaptive camera pose estimation, and mask-aware Gaussian reconstruction, the proposed framework eliminates the need for manual specimen isolation prior to three-dimensional reconstruction. Experiments on a newly collected dataset comprising 16 insect trays of varying specimen density demonstrate that TRACE reliably produces identity-consistent specimen datasets suitable for downstream reconstruction under unconstrained indoor laboratory conditions. 
The proposed dataset generation strategy improves appearance consistency and crop stability while preserving sufficient multi-view observations for successful reconstruction, achieving an end-to-end track-level yield of 66.7\%; among the 243 datasets that pass the reconstruction eligibility criteria, 97.9\% are successfully reconstructed.
TRACE provides a practical step towards scalable, automated digitisation of natural history collections using a single moving camera. Future work will investigate automatic specimen label reconstruction and transcription through multi-view label fusion, together with more robust pose estimation and reconstruction for highly occluded or densely packed specimens.

{\small
\bibliographystyle{ieee}
\bibliography{references}

@inproceedings{schonberger2016structure,
  title={Structure-from-motion revisited},
  author={Schonberger, Johannes L and Frahm, Jan-Michael},
  booktitle={Proceedings of the IEEE conference on computer vision and pattern recognition},
  pages={4104--4113},
  year={2016}
}

@inproceedings{bewley2016simple,
  title={Simple online and realtime tracking},
  author={Bewley, Alex and Ge, Zongyuan and Ott, Lionel and Ramos, Fabio and Upcroft, Ben},
  booktitle={2016 IEEE international conference on image processing (ICIP)},
  pages={3464--3468},
  year={2016},
  organization={Ieee}
}

@inproceedings{zhang2022bytetrack,
  title={Bytetrack: Multi-object tracking by associating every detection box},
  author={Zhang, Yifu and Sun, Peize and Jiang, Yi and Yu, Dongdong and Weng, Fucheng and Yuan, Zehuan and Luo, Ping and Liu, Wenyu and Wang, Xinggang},
  booktitle={European conference on computer vision},
  pages={1--21},
  year={2022},
  organization={Springer}
}

@article{plum2021scant,
  title={scAnt—an open-source platform for the creation of 3D models of arthropods (and other small objects)},
  author={Plum, Fabian and Labonte, David},
  journal={PeerJ},
  volume={9},
  pages={e11155},
  year={2021},
  publisher={PeerJ Inc.}
}

@article{yang2021associating,
  title={Associating objects with transformers for video object segmentation},
  author={Yang, Zongxin and Wei, Yunchao and Yang, Yi},
  journal={Advances in Neural Information Processing Systems},
  volume={34},
  pages={2491--2502},
  year={2021}
}

@article{aharon2022bot,
  title={BoT-SORT: Robust associations multi-pedestrian tracking},
  author={Aharon, Nir and Orfaig, Roy and Bobrovsky, Ben-Zion},
  journal={arXiv preprint arXiv:2206.14651},
  year={2022}
}

@inproceedings{wojke2017simple,
  title={Simple online and realtime tracking with a deep association metric},
  author={Wojke, Nicolai and Bewley, Alex and Paulus, Dietrich},
  booktitle={2017 IEEE international conference on image processing (ICIP)},
  pages={3645--3649},
  year={2017},
  organization={IEEE}
}

@inproceedings{wang2025vggt,
  title={Vggt: Visual geometry grounded transformer},
  author={Wang, Jianyuan and Chen, Minghao and Karaev, Nikita and Vedaldi, Andrea and Rupprecht, Christian and Novotny, David},
  booktitle={Proceedings of the Computer Vision and Pattern Recognition Conference},
  pages={5294--5306},
  year={2025}
}

@article{dendorfer2021motchallenge,
  title={MOTChallenge: A Benchmark for Single-Camera Multiple Target Tracking: P. Dendorfer et al.},
  author={Dendorfer, Patrick and Osep, Aljosa and Milan, Anton and Schindler, Konrad and Cremers, Daniel and Reid, Ian and Roth, Stefan and Leal-Taix{\'e}, Laura},
  journal={International Journal of Computer Vision},
  volume={129},
  number={4},
  pages={845--881},
  year={2021},
  publisher={Springer}
}

@article{luiten2021hota,
  title={Hota: A higher order metric for evaluating multi-object tracking},
  author={Luiten, Jonathon and Osep, Aljosa and Dendorfer, Patrick and Torr, Philip and Geiger, Andreas and Leal-Taix{\'e}, Laura and Leibe, Bastian},
  journal={International journal of computer vision},
  volume={129},
  number={2},
  pages={548--578},
  year={2021},
  publisher={Springer}
}

@inproceedings{ravi2025sam,
  title={Sam 2: Segment anything in images and videos},
  author={Ravi, Nikhila and Gabeur, Valentin and Hu, Yuan-Ting and Hu, Ronghang and Ryali, Chaitanya and Ma, Tengyu and Khedr, Haitham and R{\"a}dle, Roman and Rolland, Chloe and Gustafson, Laura and others},
  booktitle={International Conference on Learning Representations},
  volume={2025},
  pages={28085--28128},
  year={2025}
}

@inproceedings{cheng2022xmem,
  title={Xmem: Long-term video object segmentation with an atkinson-shiffrin memory model},
  author={Cheng, Ho Kei and Schwing, Alexander G},
  booktitle={European conference on computer vision},
  pages={640--658},
  year={2022},
  organization={Springer}
}

@misc{carion2025sam3segmentconcepts,
      title={SAM 3: Segment Anything with Concepts},
      author={Nicolas Carion and Laura Gustafson and Yuan-Ting Hu and Shoubhik Debnath and Ronghang Hu and Didac Suris and Chaitanya Ryali and Kalyan Vasudev Alwala and Haitham Khedr and Andrew Huang and Jie Lei and Tengyu Ma and Baishan Guo and Arpit Kalla and Markus Marks and Joseph Greer and Meng Wang and Peize Sun and Roman Rädle and Triantafyllos Afouras and Effrosyni Mavroudi and Katherine Xu and Tsung-Han Wu and Yu Zhou and Liliane Momeni and Rishi Hazra and Shuangrui Ding and Sagar Vaze and Francois Porcher and Feng Li and Siyuan Li and Aishwarya Kamath and Ho Kei Cheng and Piotr Dollár and Nikhila Ravi and Kate Saenko and Pengchuan Zhang and Christoph Feichtenhofer},
      year={2025},
      eprint={2511.16719},
      archivePrefix={arXiv},
      primaryClass={cs.CV},
      url={https://arxiv.org/abs/2511.16719},
}

@misc{niedermayr2024novel,
    title={Application of 3D Gaussian Splatting for Cinematic Anatomy on Consumer Class Devices},
    author={Simon Niedermayr and Christoph Neuhauser and Kaloian Petkov and Klaus Engel and Rüdiger Westermann},
    year={2024},
    eprint={2404.11285},
    archivePrefix={arXiv},
    primaryClass={cs.GR}
}

@article{gao2022nerf,
  title={Nerf: Neural radiance field in 3d vision, a comprehensive review},
  author={Gao, Kyle and Gao, Yina and He, Hongjie and Lu, Dening and Xu, Linlin and Li, Jonathan},
  journal={arXiv preprint arXiv:2210.00379},
  year={2022}
}

@article{kerbl20233d,
  title={3d gaussian splatting for real-time radiance field rendering.},
  author={Kerbl, Bernhard and Kopanas, Georgios and Leimk{\"u}hler, Thomas and Drettakis, George and others},
  journal={ACM Trans. Graph.},
  volume={42},
  number={4},
  pages={139--1},
  year={2023}
}

@article{mildenhall2021nerf,
  title={Nerf: Representing scenes as neural radiance fields for view synthesis},
  author={Mildenhall, Ben and Srinivasan, Pratul P and Tancik, Matthew and Barron, Jonathan T and Ramamoorthi, Ravi and Ng, Ren},
  journal={Communications of the ACM},
  volume={65},
  number={1},
  pages={99--106},
  year={2021},
  publisher={ACM New York, NY, USA}
}

@article{postema2025drawerdissect,
  title={DrawerDissect: Whole-drawer insect imaging, segmentation, and transcription using AI},
  author={Postema, Elizabeth G and Briscoe, Leah and Harder, Chloe and Hancock, George RA and Guarnieri, Lucy D and Eisel, Tony and Welch, Kelton and Fischer, Nicole and Johnson, Christine and Souza, Diego and others},
  year={2025},
  publisher={EcoEvoRxiv}
}

@article{mantle2012whole,
  title={Whole-drawer imaging for digital management and curation of a large entomological collection},
  author={Mantle, Beth Louise and La Salle, John and Fisher, Nicole},
  journal={ZooKeys},
  number={209},
  pages={147},
  year={2012}
}

@article{pustilnik2026copis,
  title={COPIS: A robust and versatile robotic imaging system for the 3D digitization of natural history specimens with photogrammetry},
  author={Pustilnik, Jeremy D and Rios, Genevieve S},
  journal={Methods in Ecology and Evolution},
  volume={17},
  number={5},
  pages={1617--1627},
  year={2026},
  publisher={Wiley Online Library}
}

@article{nguyen2014capturing,
  title={Capturing natural-colour 3D models of insects for species discovery and diagnostics},
  author={Nguyen, Chuong V and Lovell, David R and Adcock, Matt and La Salle, John},
  journal={PloS one},
  volume={9},
  number={4},
  pages={e94346},
  year={2014},
  publisher={Public Library of Science San Francisco, USA}
}
}

\end{document}